\documentclass[conference,letterpaper]{IEEEtran}
\usepackage{cite,amsmath,amssymb,graphicx,booktabs}
\usepackage{microtype}
\usepackage[hidelinks]{hyperref}
\hypersetup{pdftitle={ECG-CAST: Pretraining an ECG Foundation Model on Machine-Generated Interpretations},pdfauthor={Nima Hadidi, Michael Yuan, Jonathan C. Kao},pdfsubject={ECG-CAST}}
\begin{document}
\title{ECG-CAST: Pretraining an ECG Foundation Model\\on Machine-Generated Interpretations}
\author{\IEEEauthorblockN{Nima Hadidi\textsuperscript{1,2}, Michael Yuan\textsuperscript{2,3}, Jonathan C. Kao\textsuperscript{1,2,3}}
\IEEEauthorblockA{{\small\textit{\textsuperscript{1}Neuroscience Interdepartmental Program;\enspace\textsuperscript{2}Department of Electrical and Computer Engineering;\enspace\textsuperscript{3}Department of Computer Science}}\\
University of California, Los Angeles, CA, USA}}
\maketitle
\begin{abstract}
Can routine machine interpretations of electrocardiograms (ECGs) supervise an ECG foundation model? ECG-CAST (Computer-Annotated Supervised Training) is a structured state space model (S4) pretrained to predict 86 machine-reported findings on 709,587 MIMIC-IV-ECG recordings. We compared ECG-CAST with an identical 250~Hz S4 trained from scratch with R-Drop. On six echocardiographic outcomes in EchoNext, pretraining improved macro AUROC at all eight training sizes for each of three seeds. Mean gains peaked at 410 labeled ECGs (+0.0452, from 0.7218 to 0.7670) and fell to 0.0052 at 26,218 ECGs. Pretraining improved mean macro AUROC on 10 of 11 benchmark tasks, raising the nine-dataset mean from 0.9275 to 0.9386. Three existing ECG foundation models fine-tuned using a published protocol averaged 0.9291--0.9315. These results demonstrate that supervision from routine machine-generated ECG interpretations can yield a compact, competitive foundation model that transfers to echocardiographic outcomes not used as pretraining targets, particularly when labeled ECGs are scarce.
\end{abstract}

\section{Introduction}
A routine 12-lead electrocardiogram (ECG) often comes with a preliminary interpretation generated by the recording device. Such reports characterize rhythm, conduction, and waveform morphology. Could learning to predict these findings also help a model recognize conditions that the device does not report?

Many ECG foundation models learn directly from large waveform archives through self-supervision~\cite{han}. ECG-FM combines masked reconstruction and contrastive learning~\cite{ecgfm}. ECG-JEPA predicts latent representations of masked ECG segments~\cite{jepa}, while ECG-CPC learns to distinguish a future segment's representation from alternatives given the preceding signal~\cite{reality}. These approaches can use recordings for which no diagnostic labels are available.

Supervised learning has also produced competitive ECG models. ECGFounder used 150 diagnostic categories from cardiologists' annotations in the Harvard--Emory ECG Database, which contains over 10 million recordings~\cite{founder}. Nolin-Lapalme et al.~\cite{deep} reported similar micro-averaged discrimination across 77 diagnoses for the directly supervised DeepECG-SL and its self-supervised counterpart. Self-supervision helped on some downstream biomarker tasks with fewer labels. This distinction motivates evaluating transfer both to familiar ECG findings and to outcomes defined independently of the ECG report.

The strength of the supervised baseline also matters. Structured state space models (S4) perform well on ECG classification~\cite{mehari}. Al-Masud et al.~\cite{reality} found that relatively few pretrained models consistently improved on an S4 trained from scratch. A subsequent study identified S4 as a strong backbone across several pretraining objectives~\cite{systematic}. In the original benchmark, the supervised S4 used 100~Hz inputs, while ECG-CPC, ECG-JEPA, and ECGFounder used 240--500~Hz inputs~\cite{reality}. We therefore first test whether finer temporal resolution narrows the gap to pretrained models. To further strengthen the supervised baseline, we incorporate R-Drop, which has improved performance across supervised learning tasks~\cite{rdrop}.

Machine interpretations make supervised pretraining possible even when the archive lacks clinician annotations for many recordings. MIMIC-IV-ECG on PhysioNet provides machine report fields for approximately 800,000 ECGs and links to cardiologist reports for just over 600,000~\cite{mimic,physionet}. Machine reports provide training targets without additional clinical reads.

Prior work has used automated interpretations in several ways. PTB-XL+ compared classifiers trained on automated diagnostic statements and human annotations~\cite{plus}. KED combined 105 standardized findings from MIMIC-IV-ECG reports with knowledge-enhanced text supervision~\cite{ked}. Altintepe and Ozyoruk pretrained a network to predict 82 binary report findings and numerical ECG measurements before adapting it to hospital admission prediction~\cite{serial}. We ask how well a single waveform encoder transfers across datasets when its entire pretraining vocabulary consists of machine-reported findings.

We introduce \textbf{ECG-CAST} (Computer-Annotated Supervised Training) and evaluate it against a matched S4 trained from scratch and three existing foundation models on 11 tasks across nine datasets. On EchoNext~\cite{echonext}, we vary the labeled training set size to assess transfer to echocardiographic outcomes under limited supervision. ECG-CAST improves over the matched S4 on 10 of 11 tasks and leads the evaluated models in nine-dataset mean AUROC, with gains extending to targets not used during pretraining.

\section{Methods}
\subsection{Model Architecture and Supervised Training}
Following prior work~\cite{mehari,reality}, we trained S4 on random 2.5-s crops of 12-lead ECGs at 100 or 250~Hz (250 or 625 samples per lead). For the 250~Hz model we resampled 500~Hz recordings and used EchoNext at its native rate. At evaluation we averaged probabilities across crops.

A pointwise linear projection mapped the 12 leads to 512 channels. Four bidirectional S4 blocks, each with state dimension 8, processed the sequence. Each block used dropout with probability 0.2, a residual connection, and layer normalization. We averaged the final features over time and applied a linear classifier with one sigmoid output per target.

\begin{table}[t]
\caption{Downstream tasks and numbers of ECG recordings}
\label{tab:cohorts}
\centering
\renewcommand{\arraystretch}{1.12}
\begin{tabular*}{\columnwidth}{@{\extracolsep{\fill}}lrrrr@{}}
\toprule
Dataset & Targets & Train & Validation & Test \\
\midrule
Ningbo & 68 & 27,836 & 3,490 & 3,482 \\
CPSC 2018 & 9 & 5,484 & 694 & 689 \\
CPSC-Extra & 33 & 2,755 & 341 & 345 \\
Georgia & 50 & 8,213 & 1,045 & 1,028 \\
Chapman & 42 & 8,520 & 1,062 & 1,064 \\
SPH & 35 & 20,616 & 2,577 & 2,577 \\
PTB-XL & 71, 23, 5 & 17,418 & 2,183 & 2,198 \\
ZZU pECG & 58 & 9,860 & 1,234 & 1,234 \\
EchoNext & 11 & 72,475 & 4,626 & 5,442 \\
\bottomrule
\end{tabular*}
\par\smallskip
\begin{minipage}{\columnwidth}\footnotesize
For PTB-XL, 71, 23, and 5 denote all ECG statements, diagnostic subclasses, and diagnostic superclasses; the tasks share the same ECG splits. EchoNext label efficiency uses six targets and one ECG per patient.
\end{minipage}
\end{table}

\textit{R-Drop.} At 250~Hz we compared binary cross-entropy (BCE) alone with BCE regularized by R-Drop~\cite{rdrop}, which encourages two predictions of the same input to agree under independent dropout masks. We used a Bernoulli distribution for each finding because multiple findings can occur together. For logits $z_1,z_2$ from two passes of the same crop, let $p_i=\sigma(z_i)$ and let $\ell(y,p_i)$ denote the BCE for target $y$. Our per-target loss was
\begin{equation}
\mathcal{L}=\frac{\ell(y,p_1)+\ell(y,p_2)}{2}
+\frac{\lambda}{2}(p_1-p_2)(z_1-z_2).
\label{eq:rdrop}
\end{equation}
The second term penalizes disagreement using the average of the two directed Kullback--Leibler divergences between the Bernoulli distributions, weighted by $\lambda$. We averaged over observed example--label pairs and increased $\lambda$ linearly from 0 to 5 using a three-epoch warmup fixed a priori. The BCE control used a single forward pass.

We selected 250~Hz inputs and $\lambda=5$ using EchoNext validation macro AUROC with S4 trained from scratch; test scores did not inform selection. We used AdamW with a constant learning rate and weight decay of $10^{-3}$, and a batch size of 64. This recipe was applied unchanged across all tasks, pretraining, and fine-tuning.

\subsection{Pretraining on Machine-Generated Interpretations}
We pretrained on 709,587 MIMIC-IV-ECG v1.0~\cite{mimic} recordings, holding out the remaining 79,372 recordings by patient. The waveform was the sole model input. All pretraining targets came from the machine interpretation fields \texttt{report\_0} through \texttt{report\_17}.

We used regular expressions to search the machine-generated reports for 94 candidate ECG findings spanning rhythm, conduction, chamber enlargement and hypertrophy, axis and morphology, infarct patterns, repolarization, and pacing. We retained the 86 findings with at least one affirmed example in the training split. An affirmed current finding received a positive label. We treated explicitly negated and unmentioned findings as negative. We masked uncertain, comparison-only, and conflicting findings in both terms of (\ref{eq:rdrop}). For example, a report of sinus rhythm with a possible inferior infarct supplied a positive rhythm label while leaving the infarct label unscored.

All downstream experiments used the epoch-20 pretraining checkpoint, following the training duration in~\cite[Tables~19--23 and~25]{systematic}. For each task we replaced the classifier with a randomly initialized head, reset the optimizer, and fine-tuned the entire network. The matched S4 control used the same downstream procedure with a randomly initialized encoder.

\subsection{Downstream Evaluation}
\textit{Tasks and splits.} We used the 11-task, nine-dataset suite from the architecture and MIMIC-IV-ECG pretraining comparisons of Al-Masud and Strodthoff~\cite[Appendices~D, F, and~H]{systematic} (Table~\ref{tab:cohorts}). The adult ECG interpretation datasets comprised Ningbo, CPSC 2018, CPSC-Extra, and Georgia from the 2021 PhysioNet Challenge~\cite{challenge}, as well as Chapman~\cite{chapman}, Shandong Provincial Hospital (SPH)~\cite{sph}, and PTB-XL~\cite{ptb}. We trained each PTB-XL task separately. ZZU pECG~\cite{zzu} evaluated pediatric ECG interpretation. EchoNext v1.1.1~\cite{echonext} evaluated 11 echocardiographic outcomes using ECGs as inputs.

We used the released PTB-XL and EchoNext splits. We reconstructed the remaining folds following the benchmark procedure, sorting the Challenge records lexicographically before stratification. Because we could not verify all original fold assignments, we reran every model on the same splits with three downstream training seeds.

\begin{table*}[t]
\caption{Test macro AUROC and the gain from machine-supervised pretraining}
\label{tab:results}
\centering
\renewcommand{\arraystretch}{1.05}
\setlength{\tabcolsep}{2.5pt}
\begin{tabular*}{\textwidth}{@{\extracolsep{\fill}}lccccccccc@{}}
\toprule
& \multicolumn{4}{c}{Trained from scratch} & \multicolumn{4}{c}{Pretrained and fine-tuned} & \\
\cmidrule(lr){2-5}\cmidrule(lr){6-9}
Task & Net1D & S4 100 Hz & S4 250 Hz & S4 250 Hz + R-Drop & ECG-CPC & ECG-JEPA & ECGFounder & ECG-CAST & Gain \\
\midrule
\multicolumn{10}{l}{\textit{Adult ECG interpretation}} \\
Ningbo & 0.9618 & 0.9692 & 0.9694 & 0.9701 & 0.9709 & 0.9697 & 0.9724 & \underline{\textbf{0.9773}} & +0.0072 \\
CPSC 2018 & 0.9652 & 0.9678 & 0.9674 & 0.9715 & 0.9713 & \textbf{0.9738} & 0.9736 & \underline{\textbf{0.9781}} & +0.0066 \\
CPSC-Extra & 0.8351 & 0.8458 & 0.8529 & 0.8622 & 0.8908 & 0.8965 & \underline{\textbf{0.9108}} & \textbf{0.9049} & +0.0428 \\
Georgia & 0.9040 & 0.9069 & 0.9141 & 0.9170 & 0.9207 & 0.9161 & 0.9243 & \underline{\textbf{0.9356}} & +0.0185 \\
Chapman & 0.9527 & 0.9588 & 0.9623 & 0.9666 & 0.9590 & 0.9718 & 0.9698 & \underline{\textbf{0.9769}} & +0.0103 \\
SPH & 0.9650 & 0.9745 & 0.9796 & 0.9828 & 0.9793 & 0.9778 & 0.9826 & \underline{\textbf{0.9858}} & +0.0030 \\
PTB-XL (all statements) & 0.9291 & 0.9418 & 0.9436 & \underline{\textbf{0.9481}} & \textbf{0.9473} & 0.9376 & 0.9347 & \textbf{0.9480} & $-0.0001$ \\
PTB-XL (subclasses) & 0.9221 & 0.9364 & 0.9383 & 0.9427 & 0.9391 & 0.9365 & \textbf{0.9449} & \underline{\textbf{0.9489}} & +0.0062 \\
PTB-XL (superclasses) & 0.9276 & 0.9320 & 0.9331 & 0.9360 & 0.9332 & 0.9237 & 0.9348 & \underline{\textbf{0.9411}} & +0.0050 \\
\midrule
\multicolumn{10}{l}{\textit{Pediatric ECG interpretation}} \\
ZZU pECG & 0.8740 & 0.8889 & 0.8794 & 0.8981 & 0.8901 & \underline{\textbf{0.9093}} & \textbf{0.9007} & \textbf{0.9065} & +0.0084 \\
\midrule
\multicolumn{10}{l}{\textit{Structural heart disease}} \\
EchoNext & 0.8102 & 0.8213 & 0.8218 & 0.8312 & \textbf{0.8335} & 0.8094 & 0.8144 & \underline{\textbf{0.8345}} & +0.0033 \\
\midrule
\textbf{Mean (9 datasets)} & 0.9108 & 0.9194 & 0.9212 & 0.9275 & 0.9292 & 0.9291 & 0.9315 & 0.9386 & +0.0111 \\
\bottomrule
\end{tabular*}
\par\smallskip
\begin{minipage}{\textwidth}\footnotesize
Scores average three training seeds. Highest task means are bold and underlined; other bold scores are not significantly worse (paired bootstrap, 95\% CI). Gain is ECG-CAST minus S4 250~Hz + R-Drop. PTB-XL uses 71 statements, 23 diagnostic subclasses, or 5 diagnostic superclasses. The descriptive mean weights nine datasets equally, using only PTB-XL (all statements).
\end{minipage}
\end{table*}

\textit{Comparators.} We trained Net1D and the 100~Hz S4 from scratch. We selected ECG-CPC, ECG-JEPA, and ECGFounder for their performance on adult ECG interpretation and their inclusion in the EchoNext label-efficiency benchmark~\cite{han,reality}. We reran full fine-tuning of the publicly released checkpoints using the protocol of Al-Masud et al.~\cite{reality}. ECG-CPC used 2.5-s inputs at 240~Hz, ECG-JEPA used 10-s inputs at 250~Hz, and ECGFounder and Net1D used 2.5-s inputs at 500~Hz. ECG-CAST has approximately 2.2M parameters, fewer than ECG-CPC (3.8M), ECGFounder (33.8M), and ECG-JEPA (87.2M)~\cite{reality}.

The published protocol assigns learning rates of $10^{-3}$ to the prediction head and $10^{-4}$ and $10^{-5}$ to successive groups of layers toward the input. We used these rates for all three pretrained comparators without R-Drop. In the benchmark's ablation~\cite[Table~33]{reality}, differential rates improved ECG-CPC and ECG-JEPA on all three tasks tested, while ECGFounder scored 0.001--0.002 higher with uniform rates. ECG-CAST used a uniform rate and R-Drop. The comparison with existing foundation models evaluates complete training pipelines. The matched S4 comparison isolates the effect of encoder initialization.

\textit{Selection and scoring.} For each 100-epoch downstream run, we selected the earliest checkpoint maximizing validation macro AUROC, the unweighted mean of label-wise areas under the receiver operating characteristic curve. We used the same metric on the test set and assigned 0.5 to labels for which only one class was present. The overall mean weighted each dataset equally, counting only PTB-XL (all).\par\smallskip\noindent\textit{Statistical comparisons.} Following Al-Masud et al.~\cite{reality}, we compared each model with the model having the highest unrounded mean per task using 1,000 paired bootstrap resamples of test ECGs with replacement. Each resample used identical indices for both models and all three seeds; macro AUROCs were calculated per seed and then averaged. Differences were significant when their unadjusted 95\% percentile interval excluded zero.

\textit{Label efficiency.} Following the EchoNext experiment of Al-Masud et al.~\cite{reality}, we restricted the scaling analysis to six prevalent outcomes. These were left ventricular ejection fraction (LVEF) $\leq45\%$, maximum left ventricular (LV) wall thickness $\geq13$~mm, at least moderate tricuspid regurgitation (TR), at least moderate right ventricular (RV) systolic dysfunction, pulmonary artery systolic pressure (PASP) $\geq45$~mmHg, and peak TR velocity $\geq3.2$~m/s.

We retained one ECG per patient. At each fraction from $1/128$ to 1 in powers of two, we independently sampled the training and validation sets, stratifying by the six outcomes, age bin, and sex. We used three downstream training seeds for all five models, holding cohorts and pretrained checkpoints fixed. Training sizes ranged from 204 to 26,218 ECGs and validation sizes from 36 to 4,626. All runs used the same 5,442 test ECGs. The main 11-outcome benchmark included repeat training ECGs from the same patient, explaining its larger training set.

For visualization, we fit $1-\mathrm{macro\,AUROC}=aN^{-b}+c$ to each model's eight seed-averaged scores by nonlinear least squares with $a,b,c\geq0$, where $N$ denotes the number of training ECGs. We averaged within-seed differences in observed test scores.

\begin{figure*}[t]
\centering
\includegraphics[width=\textwidth]{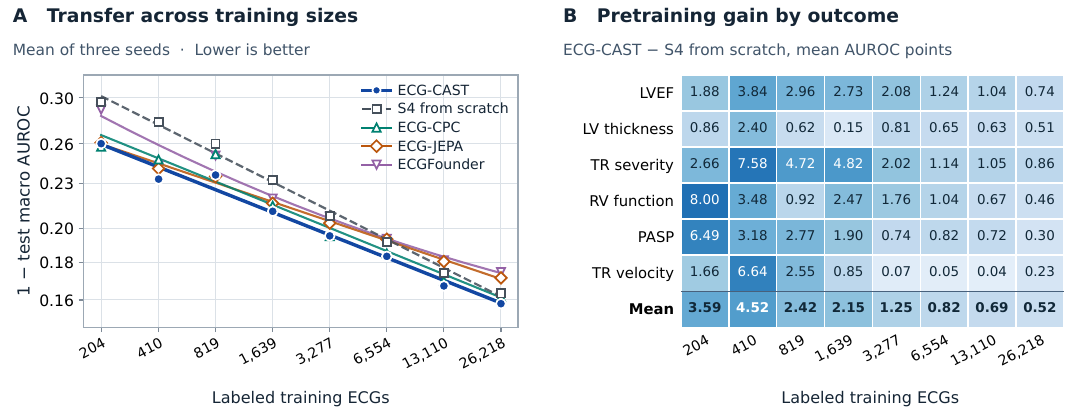}
\caption{EchoNext label efficiency on six echocardiographic outcomes, averaged over three downstream training seeds. (A) Markers show one minus the mean test macro AUROC on the same 5,442 ECGs. Lines show power-law fits on logarithmic axes. (B) Each cell gives 100 times the mean paired difference in test AUROC between ECG-CAST and the matched 250~Hz S4 trained from scratch. Darker blue indicates a larger gain. The mean row averages the six outcomes at each training size.}
\label{fig:eff}
\end{figure*}

\section{Results}
\subsection{Sampling Rate and R-Drop}
Increasing the S4 sampling rate from 100 to 250~Hz raised mean macro AUROC from 0.9194 to 0.9212 (Table~\ref{tab:results}). Seven of nine datasets showed gains, the largest on Georgia (+0.0072), CPSC-Extra (+0.0071), and SPH (+0.0051). Scores fell by 0.0095 on ZZU pECG and 0.0004 on CPSC 2018.

Adding R-Drop improved all nine dataset means and raised the overall mean to 0.9275. The largest increase was on ZZU pECG, from 0.8794 to 0.8981. Together, the two changes closed 67\% of the gap between the 100~Hz S4 and ECGFounder, reducing it from 0.0120 to 0.0040.

\subsection{Performance with Supervised Pretraining}
With the 250~Hz S4 and R-Drop held fixed, pretraining raised the nine-dataset mean from 0.9275 to 0.9386, a gain of $0.0111 \pm 0.0007$ (mean $\pm$ SD across three seeds). ECG-CAST outperformed the matched S4 on the same 10 of 11 tasks for all three seeds. Mean gains on these tasks ranged from 0.0030 on SPH to 0.0428 on CPSC-Extra, the smallest training set (2,755 ECGs). Across the other eight datasets, the mean gain was 0.0072.

ECG-CAST had the highest nine-dataset mean for each seed. ECGFounder was the closest pretrained comparator (0.9315), trailing by 0.0071. ECG-CPC averaged 0.9292 and ECG-JEPA 0.9291. All three comparator means were within 0.0023 of those calculated from the published benchmark over the same nine datasets~\cite{reality}. ECG-JEPA led the three in the published results.

ECG-CAST scored highest on six of nine datasets and was not significantly worse than the best on any task. It significantly exceeded all comparators on Ningbo, Georgia, Chapman, SPH, and PTB-XL superclasses. ECGFounder led on CPSC-Extra and ECG-JEPA on ZZU pECG. On PTB-XL (all), the matched S4 scored 0.9481 and ECG-CAST 0.9480. Pretraining improved macro AUROC by 0.0062 for diagnostic subclasses and 0.0050 for superclasses. On the 11-outcome EchoNext task, ECG-CAST and ECG-CPC scored 0.8345 and 0.8335, respectively.

\subsection{Label Efficiency on EchoNext}
ECG-CAST outperformed the matched S4 at all eight training sizes for all three seeds (Fig.~\ref{fig:eff}A). Mean gains ranged from 0.0215 to 0.0452 at the four smallest sizes (204--1,639 ECGs) and from 0.0052 to 0.0125 at the four largest (3,277--26,218 ECGs).

The largest mean gain occurred at 410 ECGs (0.7670 vs. 0.7218). With roughly four times as many ECGs (1,639), the S4 trained from scratch scored 0.7677.

\begin{samepage}
Among the five models, ECG-CAST had the highest mean macro AUROC at five of eight training sizes. ECG-CPC led at 204 and 3,277 ECGs and ECG-JEPA at 819. At 3,277 ECGs the two highest scores differed by less than 0.0002. At 26,218 ECGs, ECG-CAST averaged 0.8418, ECG-CPC 0.8386, and the matched S4 0.8367.\par
\end{samepage}

Pretraining improved mean AUROC for all six outcomes at all eight training sizes (48 of 48 comparisons, Fig.~\ref{fig:eff}B). With 410 ECGs, TR severity and peak TR velocity showed the largest mean gains, 0.0758 and 0.0664, respectively.

\section{Discussion}
The size of the labeled training set shaped how much pretraining helped on EchoNext. At 410 training ECGs, the mean gain over training from scratch was 0.0452, while the mean scores of the four pretrained models spanned just 0.0147. At the largest size, the S4 trained from scratch came within 0.0019 of ECG-CPC. A comparison restricted to the largest training set would obscure much of the benefit of pretraining.

Shared waveform features may explain why pretraining helped on ECG interpretation tasks. For instance, predicting a machine report of bundle branch block may teach an encoder to represent QRS duration and morphology. Fine-tuning can then adapt the decision rule to a new set of diagnostic conventions, even when machine and clinical interpretations differ~\cite{plus}.

On EchoNext, the targets come from imaging. An ECG interpretation may mention voltage criteria for ventricular hypertrophy, but the pretraining targets contain no measurement of wall thickness, ejection fraction, or regurgitant jet velocity. One possibility is that learning to recognize rhythm, conduction, and morphology helps the encoder capture electrical correlates of cardiac structure and function. With these features available, fewer labeled examples may be needed to learn the association with echocardiographic findings.

Machine supervision is practical because recording devices already produce reports. Once the vocabulary and uncertainty conventions are mapped, an archive supplies pretraining targets without additional annotation. Other reporting systems may require adapting those rules.

\textit{Limitations.} The three downstream training seeds capture variation across runs on fixed data splits. We used one sampled cohort per EchoNext fraction. The foundation models also differ in architecture, pretraining data, and fine-tuning procedure.

\section{Conclusion}
Machine-generated ECG interpretations are a readily available source of supervision for ECG foundation models. With downstream training held fixed, ECG-CAST outperformed the matched S4 on 10 of 11 tasks. On EchoNext, the benefit was largest when labeled ECGs were scarce.

Code, pretrained weights, report extraction rules, and aggregate results are available at \mbox{\href{https://github.com/nhadidi/ECG-CAST}{\nolinkurl{github.com/nhadidi/ECG-CAST}}}.

\clearpage
\section*{Acknowledgment}
OpenAI ChatGPT (GPT-6) assisted with drafting and revising the abstract and Sections I--V, checking references, and generating tables and Fig.~\ref{fig:eff} from the authors' results. Anthropic Claude reviewed the draft and suggested revisions to the title, abstract, framing of the comparisons, and discussion. OpenAI Codex assisted with implementing training and evaluation code and exploring regularization methods.

\IEEEtriggeratref{9}
\bibliographystyle{IEEEtran}
\bibliography{references}
\end{document}